\pdfoutput=1

\documentclass[10pt,twocolumn,letterpaper]{article}

\usepackage[pagenumbers]{cvpr} %

\usepackage{microtype}

\usepackage{multirow}
\usepackage{colortbl}
\usepackage[varqu,scaled=0.95,spacing=.33em,stretch=.15em,shrink=.06em]{zi4}

\definecolor{gategreen}{HTML}{3A9A5B}
\definecolor{futureblue}{HTML}{6FA8DC}
\definecolor{actionorange}{HTML}{EE9A55}
\definecolor{bestcell}{gray}{0.945}%
\definecolor{seencell}{HTML}{F5E3DF}%
\DeclareRobustCommand{\seenbox}[1]{{\setlength{\fboxsep}{1pt}\colorbox{seencell}{\vphantom{Rg}#1}}}%
\definecolor{jointteal}{HTML}{14898A}  %
\definecolor{vfgray}{HTML}{C8553D}     %
\newcommand{\gain}[1]{\textbf{\textcolor{jointteal}{#1}}}
\newcommand{\loss}[1]{\textbf{\textcolor{vfgray}{#1}}}

\newcommand{\method}{Cardea\xspace}

\newcommand{\gate}{\gamma}                       %
\newcommand{\gpol}{g_{\phi}}                   %
\newcommand{\Cset}{\mathcal{C}}                  %
\newcommand{\Fset}{\mathcal{F}}                  %
\newcommand{\Aset}{\mathcal{A}}                  %
\newcommand{\vf}{\mathbf{f}}                     %
\newcommand{\va}{\mathbf{a}}                     %
\newcommand{\vc}{\mathbf{c}}                     %

\newcommand{\veps}{\boldsymbol{\epsilon}}
\newcommand{\E}{\mathbb{E}}

\newcommand{\sd}[1]{{\scriptsize\textcolor{gray}{$\pm$#1}}}  %

\usepackage{pifont}
\newcommand{\cmark}{\ding{51}}%
\newcommand{\xmark}{\ding{55}}%
\makeatletter
\renewcommand\paragraph{\@startsection{paragraph}{4}{\z@}{0.5em \@plus 0.2em \@minus 0.1em}{-1em}{\normalfont\normalsize\bfseries}}
\makeatother

\definecolor{cvprblue}{rgb}{0.21,0.49,0.74}
\usepackage[pagebackref,breaklinks,colorlinks,allcolors=cvprblue]{hyperref}

\def\confName{CVPR}
\def\confYear{2027}

\title{\textsc{Cardea}: Learning How Much Robot Policies Should Rely on Imagination}

\author{Xiuyu Yang\quad Haoyu Zhen\quad Yuncong Yang\quad Junyi Cao\quad Xueyang Yu\quad Chuang Gan\\
\\
University of Massachusetts Amherst\\
}

\begin{document}
\twocolumn[{%
\renewcommand\twocolumn[1][]{#1}%
\maketitle
\vspace{-2.2em}
\begin{center}
  \centering
  \includegraphics[width=\textwidth]{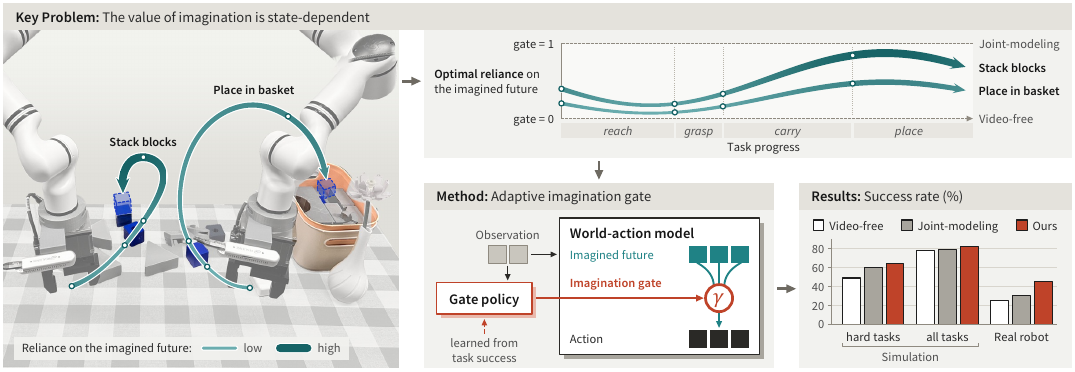}%
  \captionof{figure}{%
    \textbf{Overview.}
    Experiments show that the optimal reliance on the imagined future differs across tasks and even within an episode, which reveals the key problem: the value of imagination is state-dependent.
    \method places an imagination gate $\gate$ on the attention from the actions to the imagined future, and a gate policy learned from task success sets $\gate$ in each state.
    The bars show that it outperforms the video-free and joint-modeling policies on the seven hard tasks and all tasks of RoboTwin 2.0 and on a real robot.}
  \label{fig:teaser}
\end{center}
\vspace{0.6em}
}]

\def\endabstract{\unskip\vspace{12pt}}
\begin{abstract}
Joint video-action models, or world action models, generate an imagined future with each action chunk, which their actions attend to.
The joint-modeling policy always fully relies on it and the video-free policy never does, yet neither is best on every task.
We present \textbf{\method}, which learns how much to rely on the imagined future in each state.
An imagination gate scales the attention from action tokens to the imagined future and leaves the future itself unchanged.
Its two ends recover the two fixed policies exactly, and training only at these ends yields plausible actions at every gate in between.
A lightweight gate policy, learned from task success on top of the frozen model, then sets the gate before each action chunk.
On RoboTwin 2.0, \method reaches a success rate of 63.8\% on seven hard tasks, outperforming the best endpoint policies (59.7\%) and best-of-three fixed gate oracle (61.3\%).
On a real robot, \method (45\%) also outperforms both fixed policies (25.0\% and 30.0\%).
Moreover, the learned gates reveal how the reliance on the imagined future changes as the state evolves.
Code and models will be released\iftoggle{cvprfinal}{ at \url{https://orangesodahub.github.io/Cardea/}}{}.
\end{abstract}

\section{Introduction}
\label{sec:intro}

Joint video-action models, also called world action models, build robot policies on video generation models~\cite{liao2026genie,kim2026cosmos,pai2026mimic,ye2026world,li2026causal,yuan2026fastwam}.
Given the current observation and a language instruction, they generate a short imagined future of the scene together with an action chunk, and the actions attend to this future.
What the actions gain from the imagined future depends on what it shows and on how much the actions rely on it.
Prior work finds that stronger video models improve what the imagined future shows and, with it, the actions~\cite{ye2026world,pai2026mimic}.
But how much should the actions rely on the imagination?

The two common designs fix this reliance at full or at none.
The joint-modeling policy fully allows the actions to attend to the imagined future, while the video-free policy of Fast-WAM~\cite{yuan2026fastwam} masks this reliance and generates no imagined future at test time.
Fast-WAM finds the two policies perform similarly on average, yet the joint-modeling policy is 13 points higher on Hanging Mug and 38 points lower on Press Stapler as shown in \cref{fig:observation}.
Our observation is that the best reliance changes even across the scenes and along an episode within a task, as \cref{fig:teaser} illustrates.

In the mixture-of-transformers (MoT) model of Fast-WAM~\cite{liang2025mixture,yuan2026fastwam}, the imagined future reaches the actions through a single attention, from action tokens to future tokens.
The model encodes the current observation without attending to the future, and generates the future without attending to the actions.
Scaling this attention path thus changes how much the actions rely on the imagined future, but not what it shows.
We present \textbf{\method}, which makes this reliance a continuous variable of one model and learns to set it in each state, as illustrated in \cref{fig:teaser}.
Its imagination gate, a single scalar $\gate\in[0,1]$ shared by all layers, adds $\log\gate$ to the logits of this attention path.
At $\gate{=}1$ and $\gate{=}0$, the gate recovers the joint-modeling and video-free policies exactly.

To make every gate produce plausible actions, we train the model only at the two ends, $\gate\in\{0,1\}$, which is condition dropout~\cite{ho2022classifier} applied to the imagined future.
Each end then matches a model trained for it alone, and the untrained gates in between move the actions smoothly from one end to the other.
No label says which gate a state calls for, so a lightweight gate policy on top of the frozen model learns it from task success and sets the gate before each action chunk.
And unlike methods that learn how far to denoise the imagined future~\cite{huang2026noisegate,sun2026sants}, \method leaves it unchanged.

On seven hard tasks of RoboTwin 2.0~\cite{chen2026robotwin}, \method reaches a success rate of 63.8\%, above the fixed endpoint policies (59.7\%) and best-of-three oracle fixed gate tuned per task.
\method also outperforms classifier-free guidance between the two ends, which needs two forward passes, and fine-tuning and flow-based RL at the same training cost.
On a real dual-arm robot, it again outperforms both fixed policies (45\% against 30\%/25\%).
Beyond success rates, the learned gate reveals that the reliance follows the semantic phases of manipulation and differs across scenes and tasks without any phase labels.
World action models can thus gain from learning how much to rely on their imagination, not only from imagining better.
\section{Related Work}
\label{sec:related}

\paragraph{World action models.}
Many robot policies act on an imagined future~\cite{shen2026world,lu2026world}, which can be a video plan~\cite{du2023learning,ko2024learning,du2024video,zhou2024robodreamer,liang2024dreamitate,chen2026large}, a future generated with the actions~\cite{guo2024prediction,li2025unified,zhu2025unified,shen2025videovla,kim2026cosmos,ye2026world,bi2026motus,zhen2026action,nvidia2026gr00t2,nvidia2026cosmos3,bi2026motus2,tian2025predictive,zhao2025cotvla,liang2025video,cen2025worldvla,yan2026flex,xu2026next}, a partly denoised future~\cite{hu2025video,liao2026genie,li2026causal,pai2026mimic,guo2026vpp2,liu2026geact,wen2024vidman,zhang2026imagewam}, or a latent future~\cite{huang2026foresight,chen2026lawam,zhang2026keep}.
Video-free policies act without it, whether trained on demonstrations~\cite{chi2023diffusion,black2025pi0,black2025pi05,luo2026being}, on generated videos~\cite{yang2024learning,yang2026orv}, or from task success~\cite{ren2025diffusion,chen2025pirl,li2026simplevla,wagenmaker2025steering}.
Fast-WAM~\cite{yuan2026fastwam} keeps video prediction only as a training signal and finds this video-free policy close to its joint-modeling one on average.
Others find the imagined future needed for generalization~\cite{zhou2026what,mishra2026understanding} but harmful on some precision tasks~\cite{zhang2026utility}.
Each design fixes this choice across states.

\paragraph{Adaptive imagination.}
Instead of fixing a mode before acting~\cite{bao2023one,zhu2025unified,bi2026motus,team2026motubrain}, recent methods adapt the use of the imagined future to the state~\cite{feng2026harmowam,tang2026dreaming,zhang2026veoact,li2026elastic,wang2026anystep,wang2026trust,lu2026rise,ye2026rethink,li2026commit}.
Temporal Ratio~\cite{mishra2026understanding} strengthens guidance~\cite{ho2022classifier,song2025history,kim2026completion} by a hand-set rule when the actions attend more to the imagined future.
NoiseGate~\cite{huang2026noisegate} learns from task success, on a frozen model, the noise level of each future latent, while others post-train the model itself~\cite{qian2026wamrl,ge2026vampo,guo2026loopwam}.
Concurrent work Utility-WAM~\cite{zhang2026utility} corrects the future-conditioned actions on a frozen model and skips generating the future where it brings no gain.
Another concurrent work ProWAM~\cite{zhu2026prowam} biases the attention from the actions to the imagined future by the estimated task progress, supervised by heuristic phase labels.
\method instead learns one continuous gate on this attention from task success.

\suppressfloats[t]
\begin{table}[t]
  \centering
  \caption{%
    \textbf{Per-task comparison of the two policies.}
    Success rate (\%) of the video-free (VF) and joint-modeling (JM) policies of Fast-WAM~\cite{yuan2026fastwam} on the RoboTwin tasks~\cite{chen2026robotwin} where they differ most (trained on clean + randomized full data).
    $\Delta$: JM minus VF.
    Means over all 50 tasks: VF 91.9, JM 90.8.}
  \label{fig:observation}
  \footnotesize
  \setlength{\tabcolsep}{3pt}
  \begin{tabular}{@{}lccc@{\hspace{9pt}}lccc@{}}
    \toprule
    \multicolumn{4}{@{}c}{$\Delta>0$} & \multicolumn{4}{c@{}}{$\Delta<0$} \\
    \cmidrule(r){1-4}\cmidrule(l){5-8}
    Task & VF & JM & $\Delta$ & Task & VF & JM & $\Delta$ \\
    \midrule
    Hanging mug & 58 & 71 & \gain{+13} & Open laptop    & 98 & 89 & \loss{$-$9} \\
    Mouse pad   & 83 & 96 & \gain{+13} & Blocks ranking & 94 & 83 & \loss{$-$11} \\
    Turn switch & 61 & 73 & \gain{+12} & Can basket     & 71 & 50 & \loss{$-$21} \\
    Stapler pad & 77 & 85 & \gain{+8}  & Press stapler  & 90 & 52 & \loss{$-$38} \\
    \bottomrule
  \end{tabular}
\end{table}

\begin{figure}[t]
  \centering
  \includegraphics[width=\linewidth]{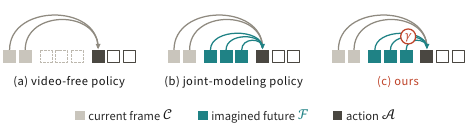}
  \caption{%
    \textbf{Reliance on the imagined future.}
    The video-free (a) and joint-modeling (b) policies fix it at none and full, while (c) makes it a continuous variable $\gate$.}
  \label{fig:policies}
\end{figure}

\begin{figure*}[t]
  \centering
  \includegraphics[width=\textwidth]{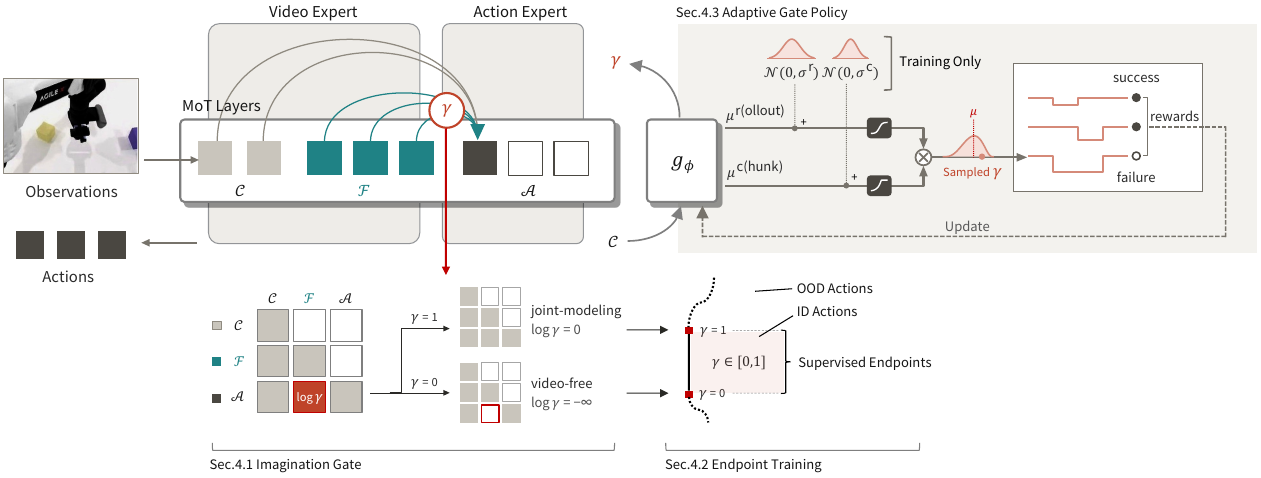}%
  \caption{%
    \textbf{Illustration of \method.}
    The imagination gate adds $\log\gate$ to the attention logits from action tokens $\Aset$ to future tokens $\Fset$, and thus its two ends recover exactly the joint-modeling and video-free policies.
    Endpoint training supervises only these ends, yet the gates in between also yield plausible in-distribution (ID) actions.
    The adaptive gate policy $\gpol$ learns a two-level hierarchy of gates from task success to form the imagination gate of each action chunk.
    }
  \label{fig:pipeline}
  \vspace{-1em}
\end{figure*}

\section{Problem Formulation}  %
\label{sec:problem}

\subsection{Preliminaries: Joint Video-Action Models}  %
\label{sec:prelim}

A joint video-action model~\cite{guo2024prediction,li2025unified,zhu2025unified,yuan2026fastwam} takes the latent $\vc$ of the current observation and a language instruction $\ell$, and generates the latent $\vf$ of a short imagined future, together with an action chunk $\va$.
Both modalities are generated with flow matching~\cite{lipman2023flow,liu2023flow}, which trains the model to predict the velocities $v^{\Fset}_\theta$ and $v^{\Aset}_\theta$ from noisy $\vf$ and $\va$ with the loss
\begin{equation}
  \mathcal{L}(\theta)=\E\big[\|v^{\Fset}_\theta-(\veps^{\Fset}-\vf)\|^2+\lambda\,\|v^{\Aset}_\theta-(\veps^{\Aset}-\va)\|^2\big],
  \label{eq:wam_loss}
\end{equation}
where $\lambda$ is a weight and $\veps^{\Fset}$ and $\veps^{\Aset}$ are noise.

We use the mainstream mixture-of-transformers (MoT) architecture~\cite{liang2025mixture} of Fast-WAM~\cite{yuan2026fastwam}, which couples a video expert with an action expert through joint self-attention.
The video expert processes the video tokens (context tokens $\Cset$ and future tokens $\Fset$), and the action expert processes action tokens $\Aset$.
The joint self-attention follows the mask of the \emph{joint-modeling policy}, where $\rightarrow$ means ``attends to'':
\begin{equation}
    \Cset \rightarrow \Cset,
    \Fset \rightarrow \Cset\cup\Fset,
    \Aset \rightarrow \Cset\cup\Fset\cup\Aset.
  \label{eq:mask}
\end{equation}

Fast-WAM further proposes what we call the \emph{video-free policy}, in which action tokens do not attend to future tokens ($\Aset\rightarrow\Cset\cup\Aset$) and $\Fset$ is not generated at inference.
Its future tokens serve only as a training signal through the video term of \cref{eq:wam_loss}.
As \cref{fig:policies}a and b show, the two policies differ only in the attention from $\Aset$ to $\Fset$.

\subsection{Reliance on the Future Imagination}  %
\label{sec:formulation}

Neither of the two policies performs best on every task.
As \cref{fig:observation} shows for Fast-WAM on RoboTwin~\cite{yuan2026fastwam,chen2026robotwin}, the two policies are close on average but differ widely on individual tasks.
Reading the imagined future helps on Hanging Mug and Turn Switch but hurts on Place Can Basket and Press Stapler.
The value of the imagined future therefore varies across tasks.
This value may also change within an episode, since manipulation difficulty varies even within a task.
Both policies, however, are constrained to a fixed reliance (100\% and 0\%) on the imagined future.

We therefore formulate the reliance as a continuous variable $\gate\in[0,1]$ of a single policy $\pi_\theta(\va\mid\vc,\ell;\gate)$, with $\gate{=}0$ and $\gate{=}1$ recovering the video-free and joint-modeling policies, as illustrated in \cref{fig:policies}c.
A reliance policy $g$ then sets $\gate=g(\vc)$ from the current state to maximize task success:
\begin{equation}
  \max_{g}\ J(g)=\E_{\tau\sim(\pi_\theta,\,g)}\big[R(\tau)\big],
  \label{eq:problem}
\end{equation}
where $R(\tau)\in\{0,1\}$ indicates whether episode $\tau$ succeeds.

Solving \cref{eq:problem} thus needs two things that current joint video-action models lack: a reliance that one model can vary, and a way to find the best reliance for each state.

\section{Method}
\label{sec:method}

As \cref{fig:pipeline} shows, \method meets the two needs of \cref{eq:problem}.
We first introduce an imagination gate that varies this reliance within one model (\cref{sec:gate}) and train the model to produce plausible actions as the gate varies continuously (\cref{sec:endpoint}); we then learn a gate policy that sets the gate from task success (\cref{sec:gatepolicy}).

\subsection{Imagination Gate}  %
\label{sec:gate}

We control the reliance on the imagined future through the joint self-attention.
Only the attention from action tokens to future tokens carries the imagined future to the actions, and the video-free and joint-modeling policies switch it off and on, respectively.
We relax this switch into a continuous \emph{imagination gate} $\gate\in[0,1]$ that scales this attention.

The gate $\gate$ acts on the attention logits, as the additive attention biases of ALiBi~\cite{press2022train} and the Forgetting Transformer~\cite{lin2025forgetting}:
\begin{equation}
  \mathrm{Attn}(\mathbf{Q},\mathbf{K},\mathbf{V})=\mathrm{softmax}\Big(\frac{\mathbf{Q}\mathbf{K}^{\top}}{\sqrt{d}}+\mathbf{M}+\mathbf{B}_\gate\Big)\mathbf{V},
  \label{eq:gate}
\end{equation}
where $\mathbf{M}$ is the joint-modeling mask and $\mathbf{B}_\gate$ has entries $\log\gate$ on $\Aset\rightarrow\Fset$ and $0$ elsewhere.
The two ends, $\gate{=}1$ and $\gate{=}0$, set these entries to $0$ and $-\infty$, which yields exactly the joint-modeling and video-free policies.
In contrast, gating the attention output~\cite{qiu2025gated} scales the whole output rather than the share of future tokens, thus it cannot yield the video-free policy exactly.
Notably, a single $\gate$ is shared by all layers and heads, adding no parameters.

Since no video token attends to action tokens, the gate leaves the imagined future unchanged and only changes the share of attention that the actions pay to it.
The gate scales the unnormalized attention on future tokens, $Z^{\Fset}$, by $\gate$, changing their share of attention from $m(1)$ to
\begin{equation}
  m(\gate)=\frac{\gate\, Z^{\Fset}}{Z^{\Cset}+\gate\, Z^{\Fset}+Z^{\Aset}}=\frac{\gate\, m(1)}{1-(1-\gate)\,m(1)},
  \label{eq:share}
\end{equation}
which rises monotonically from $0$ to $m(1)$ ($\gate\colon 0\rightarrow 1$), most steeply at small $\gate$.
As \cref{fig:attn_mass}a shows, this share in our trained model closely follows \cref{eq:share}.

\subsection{Endpoint Training}  %
\label{sec:endpoint}

The gate turns one model into a family of policies indexed by $\gate$, and the challenge is to make every one of them produce plausible actions.
A natural choice is to train on $\gate$ sampled over the whole range $[0,1]$.
However, we find that training only the two ends, $\gate\in\{0,1\}$, yields plausible actions over the whole range.
Both ends are standard policies to train, and between them the gate interpolates the share of attention on the imagined future (\cref{eq:share}).
This is analogous to classifier-free guidance~\cite{ho2022classifier}, which trains with and without a condition and then works at any guidance scale.

For each training sample, we set $\gate{=}1$ with probability $p$ and $\gate{=}0$ otherwise, and minimize \cref{eq:wam_loss} under this gate, $\min_{\theta}\E_{\gate\sim\mathrm{Bernoulli}(p)}\big[\mathcal{L}(\theta;\gate)\big]$, at the per-iteration cost of Fast-WAM.
Since future tokens never attend to action tokens, the video term of the loss does not depend on $\gate$.

\begin{figure}[t]
  \centering
  \includegraphics[width=\linewidth,trim={8.5bp 3bp 8.5bp 6bp},clip]{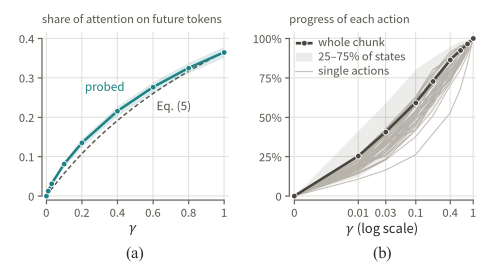}%
  \caption{%
    \textbf{Probing the imagination gate between its two ends.}
    We use 100 demonstration states from all 50 RoboTwin tasks, and fixed noise.
    (a)~Share of attention on future tokens, which follows \cref{eq:share}.
    (b)~Progress of each action from its $\gate{=}0$ to its $\gate{=}1$ value.}
  \label{fig:attn_mass}\label{fig:gamma_axis}
  \vspace{-3pt}%
\end{figure}

To verify that the actions interpolate smoothly between the two ends, we probe the trained model by sweeping $\gate$ from $0$ to $1$ while fixing the observation and noise.
We measure how far each action moves from its $\gate{=}0$ value toward its $\gate{=}1$ value, which should increase monotonically with $\gate$ if the actions follow the attention share.
As shown in \cref{fig:gamma_axis}b, the measured progress follows this expected trend, for the whole chunk as well as for single actions.
One set of weights thus serves as both policies and every policy between them.

\subsection{Adaptive Gate Policy}
\label{sec:gatepolicy}

We then make the reliance on the imagined future state-dependent with an adaptive gate policy $\gpol$, learned from task success on the frozen endpoint-trained model.
Task success is the objective of \cref{eq:problem} and needs no labels of when to rely on the imagined future.
Freezing the model keeps its capabilities and makes $\gpol$ a lightweight plug-in.

\paragraph{State-conditioned gating.}
Since actions are generated chunk by chunk, each from a new observation, $\gpol$ sets the gate once per chunk, $\gate_k=\gpol(\vc_k)$, from the observation $\vc_k$ that starts chunk $k$.
The observation reveals both the scene and the progress of the task, so the gate adapts to both without scene or progress labels.
In our experiments, however, a gate predicted directly from single observations trains unstably under the noisy episodic success, drifting or saturating over training.
We therefore decompose it into a global term $\xi$ shared by the whole task and a chunk-wise term $h_\phi(\vc_k)$, which \cref{eq:gate_policy} combines into $\gate_k$.
The global term aggregates the success of every episode of the task, so it learns from a strong and stable signal.
The chunk-wise term only captures local deviations, and we center and bound it to prevent drift and saturation (\cref{sec:impl}).

\paragraph{Gating the attention.}
To combine the two terms into one gate without interference, we multiply the global and chunk-wise gates with gating functions for each,
\begin{equation}
  \begin{aligned}
    \gate_k&=\mathrm{sigmoid}(\xi)\cdot\min\big(1,e^{u_k}\big),\\
    \log\gate_k&=\log\mathrm{sigmoid}(\xi)+\min(0,u_k),
  \end{aligned}
  \label{eq:gate_policy}
\end{equation}
where $u_k=h_\phi(\vc_k)$.
The $\min$ keeps $\gate_k\le\mathrm{sigmoid}(\xi)$, so a chunk can lower the gate of its episode but never raise it, which keeps $\gate_k$ in $[0,1]$.
Since the two gates add in log space, the gradient with respect to $\xi$ does not depend on the chunk-wise term.
The additive form, $\mathrm{sigmoid}\big(\xi+h_\phi(\vc_k)\big)$, lacks this property, since its gradient with respect to $\xi$ is scaled by the sigmoid slope at $\xi+h_\phi(\vc_k)$, which in our experiments vanishes as the chunk-wise term grows in training.
The resulting log-gate is exactly the bias $\mathbf{B}_\gate$ of \cref{eq:gate}, which every MoT layer adds to $\Aset\rightarrow\Fset$ while generating chunk $k$.

\paragraph{Learning from task success.}
We train $\gpol$ from the binary success $R(\tau)$ of each episode $\tau$, a single outcome that mainly judges the overall gate level of the episode.
We therefore perturb the global term once per episode around its learned value $b$ and share the perturbation across all chunks, so that the episode's success directly scores it.
A small per-chunk noise on the chunk-wise term lets $h_\phi$ learn which states call for a lower gate.
The gate policy thus solves \cref{eq:problem} under this two-level exploration,
\begin{equation}
  \max_{\phi,\,b}\ \E_{\substack{\xi\sim\mathcal{N}(b,\,\sigma_\xi^2)\\ u_k\sim\mathcal{N}(h_\phi(\vc_k),\,\sigma^2)}}\big[R(\tau)\big].
  \label{eq:gate_objective}
\end{equation}
We optimize \cref{eq:gate_objective} with GRPO~\cite{shao2024deepseekmath} (details in the Suppl.), which normalizes each success by the $G$ episodes of the same training scene, \ie, the same initial state of the task.
The $G$ episodes of a training scene share the initial noise of the joint video-action model, so they differ only in their gates.
In addition, we keep only training scenes whose groups contain 2 to $G{-}2$ successes, so that each group shows a contrast beyond a single chance outcome.
At test time, the gates are deterministic, with $\xi=b$ and $u_k=h_\phi(\vc_k)$, and $\gpol$ costs one small forward pass per chunk.

\subsection{Implementation Details}
\label{sec:impl}

\paragraph{Joint video-action model.}
We follow Fast-WAM~\cite{yuan2026fastwam} and initialize the video expert from Wan2.2-TI2V-5B~\cite{wan2025wan}.
Each call conditions on one observation frame of all camera views and denoises two future latent frames and a chunk of 32 actions in 10 Euler steps.
Endpoint training draws $\gate{=}1$ with probability $p{=}0.5$ and runs for 5 epochs on 4$\times$B200 GPUs.\looseness=-1

\paragraph{Gate policy.}
$h_\phi$ encodes $\vc_k$ with 3D convolutions and a 3-layer transformer of width 256, followed by an MLP, with ${<}100$M parameters in total.
It reads the same observation latent as the joint video-action model, so it needs no separate image encoder.
The global gate starts at $\mathrm{sigmoid}(b){=}0.5$, and the exploration scales are $\sigma_\xi{=}1.5$ and $\sigma{=}0.5$.
For each task, we train on a pool of 32 scenes with $G{=}8$ episodes each, taking one Adam step per collected batch for up to 250 steps on 2$\times$B200 GPUs.

\paragraph{Stabilization.}
We center $u_k$ over the chunks of each training step, so that $b$ alone carries the global component.
To prevent saturation, we rescale $u_k$ to keep $\mathrm{std}(u_k)\le 4$.
More details are provided in the Suppl.

\suppressfloats[t]

\begin{table*}[t]
  \centering
  \caption{%
    \textbf{Main results on RoboTwin 2.0}~\cite{chen2026robotwin}.
    Success rate (\%) on clean-to-clean tasks, on 100 held-out scenes per task.
    The last two columns average the seven hard tasks shown (hard) and all 50 tasks (all), with one gate policy for each.
    P.T.\ denotes embodied pretraining.
    The oracle $\gate^\star$ is the best of $\{0, 0.5, 1\}$ for each task on these scenes.
    For \method, we select the checkpoint on 64 other held-out scenes by the success rate smoothed over three evaluations, or by the raw success rate (peak), and report mean $\pm$ std over three seeds.}
  \label{tab:main}
  \small
  \setlength{\tabcolsep}{1.7pt}
  \begin{tabular}{@{}llcccccccccc@{}}
    \toprule
    & \multirow{2}{*}{Method} & \multirow{2}{*}{P.T.} & \multicolumn{7}{c}{Success rate (\%)} & \multicolumn{2}{c}{Avg.} \\
    \cmidrule(lr){4-10}\cmidrule(l){11-12}
    & & & Microwave & Mug & Switch & Can basket & Blocks & Obj.\ basket & A2B left & hard & all \\
    \midrule
    \multirow{5}{*}{Baselines}
      & Diffusion Policy (single-task)~\cite{chi2023diffusion} & \xmark & 5.0 & 8.0 & 36.0 & 18.0 & 1.0 & 15.0 & 2.0 & 12.1 & 28.0 \\
      & $\pi_0$ (single-task)~\cite{black2025pi0}   & \cmark & 80.0 & 11.0 & 27.0 & 41.0 & 7.0  & 16.0 & 31.0 & 30.4 & 46.4 \\
      & $\pi_{0.5}$~\cite{black2025pi05}      & \cmark & 86.0 & 17.0 & 52.0 & 56.0 & 45.0 & 70.0 & 71.0 & 56.7 & 70.7 \\
      & X-WAM~\cite{guo2026xwam}           & \cmark & 9.0  & 17.0 & 68.0 & 63.0 & 33.0 & 52.0 & 70.0 & 44.6 & 70.0 \\
      & Fast-WAM~\cite{yuan2026fastwam}     & \xmark & 17.0 & 14.0 & 39.0 & 77.0 & 52.0 & 82.0 & 69.0 & 50.0 & 77.8 \\
    \midrule
    \multirow{5}{*}{Ours}
            & \textcolor{gray}{\text{Oracle fixed $\gate^\star$}}
            & \textcolor{gray}{\text{\xmark}}
            & \textcolor{gray}{\text{61.0}}
            & \textcolor{gray}{\text{44.0}}
            & \textcolor{gray}{\text{47.0}}
            & \textcolor{gray}{\text{76.0}}
            & \textcolor{gray}{\text{48.0}}
            & \textcolor{gray}{\text{80.0}}
            & \textcolor{gray}{\text{73.0}}
            & \textcolor{gray}{\text{61.3}}
            & \textcolor{gray}{\text{80.1}} \\
      \cmidrule(l){2-12}
      & $\gate{=}0$ (video-free endpoint)       & \xmark & 24.0 & 41.0 & 35.0 & 76.0 & 44.0 & 60.0 & 61.0 & 48.7 & 77.6 \\
      & $\gate{=}1$ (joint-modeling endpoint)   & \xmark & 61.0 & 44.0 & 47.0 & 74.0 & 48.0 & 71.0 & 73.0 & 59.7 & 78.3 \\
      \cmidrule(l){2-12}
      & \textbf{\method} (peak) & \xmark & 67.3\sd{2.1} & 49.3\sd{2.3} & 52.7\sd{2.2} & 84.7\sd{1.6} & 47.7\sd{2.4} & 85.3\sd{1.7} & 76.3\sd{2.0} & \textbf{66.2\sd{0.8}} & 82.5 \\
      \rowcolor{bestcell}\cellcolor{white} & \textbf{\method} & \xmark & 64.6\sd{1.7} & 47.0\sd{1.8} & 51.2\sd{1.7} & 81.4\sd{1.4} & 46.2\sd{1.8} & 81.6\sd{1.5} & 74.8\sd{1.6} & \textbf{63.8\sd{0.6}} & 81.5 \\
    \bottomrule
  \end{tabular}
\end{table*}
\section{Experiments}
\label{sec:exp}

\begin{figure}[t]
  \centering
  \includegraphics[width=\linewidth,trim={1.5bp 1.5bp 1.5bp 1.5bp},clip]{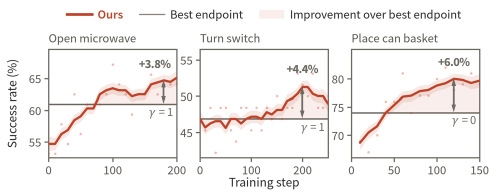}%
  \vspace{-0.6em}
  \caption{%
    \textbf{Evaluation curves of the gate policy during training.}
    Success rate on 64 held-out scenes.
    Dots are raw evaluations, and curves their 5-point moving average.
    The gray line is the better of $\gate{=}0$ and $\gate{=}1$, and the arrow marks the largest gain over it.
    }
  \label{fig:curves}
\end{figure}

\begin{figure*}[t]
  \centering
  \includegraphics[width=\textwidth]{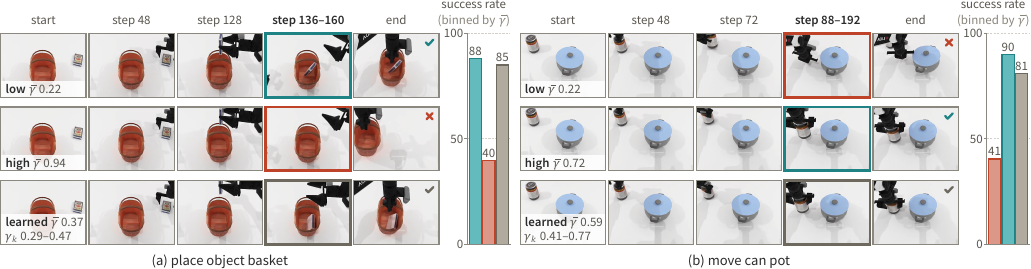}%
  \caption{%
    \textbf{Training episodes with low, high, and learned gates.}
    Each panel shows selected episodes that start from the same training scene and differ in the gate.
    Row labels give $\bar{\gate}$, the mean of $\gate_k$ over an episode, and bold frames mark the steps where the episodes diverge.
    Bars give, from left to right, the success rate of all training episodes from the scene with $\bar{\gate}<0.35$, with $\bar{\gate}\geq0.65$, and at the learned gate.}
  \label{fig:qualitative}
  \vspace{-1em}
\end{figure*}

We evaluate \method and study these questions:
1) How does \method perform against baselines, including fixed reliance (\cref{sec:main}) and existing adaptive guidance methods (\cref{sec:guidance})?
2) What does \method reveal about how reliance on the imagination varies across states (\cref{sec:analysis})?
3) Which designs make \method work (\cref{sec:ablation})?
We also validate \method on a real robot platform (\cref{sec:real-world}).
More details and discussions are in the Suppl.

\subsection{Setup}
\label{sec:setup}

\paragraph{Evaluation benchmark.}
We evaluate on RoboTwin 2.0 ~\cite{chen2026robotwin}, a simulated bimanual (Aloha-AgileX arm) benchmark of 50 tasks, and train one model on the clean demonstrations of all tasks.
Besides the mean over all 50 tasks, we report seven hard tasks that remain far from saturated, with one gate policy for each.

\paragraph{Baselines.}
The most fundamental baselines are the two ends of our endpoint-trained model (video-free and joint-modeling policies), and further, fixed gates in between.
For each task, we manually sweep the gate over $\gate \in \{0, 0.5, 1\}$ on the test scenes and take the best of them as the best-of-three oracle gate $\gate^\star$ for reference.
Comparison to them validates that the reliance should be set in each state.
Beyond these, we also compare against existing adaptive approaches, \textit{e.g.}, Temporal Ratio~\cite{mishra2026understanding}.
Moreover, we include alternative training schemes that update the policy instead of learning the gate at the matched training cost, namely continual fine-tuning (SFT) and flow-based RL~\cite{chen2025pirl}.
As a reference, we also list published policies under the same evaluation protocol, namely Diffusion Policy~\cite{chi2023diffusion}, $\pi_0$~\cite{black2025pi0}, $\pi_{0.5}$~\cite{black2025pi05}, X-WAM~\cite{guo2026xwam}, and Fast-WAM~\cite{yuan2026fastwam}.

\subsection{Comparison with Fixed Reliance}
\label{sec:main}

\Cref{tab:main} reports the success rates of \method, the fixed gates of the same model, and the published policies on RoboTwin 2.0.
Overall, \method outperforms both ends and the oracle $\gate^\star$, as well as the published policies, without embodied pretraining.
On all 50 tasks, it reaches 81.5\%, above the joint-modeling end (78.3\%) and the oracle $\gate^\star$ (80.1\%).

On the hard tasks, \method reaches 63.8\%, 4.1 points above the joint-modeling end and 2.5 points above the oracle $\gate^\star$, and it beats $\gate^\star$ on six of the seven tasks.
Taking the peak of the evaluation curve gives the same ranking with larger margins.
No fixed gate serves every task.
The joint-modeling end is far stronger on \texttt{Open Microwave}, the video-free end is better on \texttt{Place Can Basket}, and on \texttt{Place Object Basket} $\gate{=}0.5$ beats both ends.
As \cref{fig:curves} shows, on \texttt{Open Microwave}, \texttt{Turn Switch}, and \texttt{Place Can Basket}, success rises during training and passes the better end, with largest gains of 3.8, 4.4, and 6.0 points.

\begin{figure}[t]
  \centering
  \includegraphics[width=\linewidth]{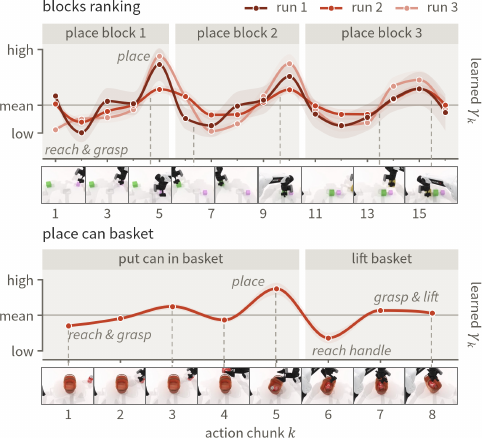}
  \caption{%
    \textbf{Chunk-wise gates of \method within an episode.}
    Gates are shown relative to each scene's mean gate on \texttt{Blocks Ranking} (top, three training runs with different learning rates) and \texttt{Place Can Basket} (bottom).
    Below each plot are head-camera frames of one successful episode, aligned with the action chunks.}
  \label{fig:progress}
  \vspace{-1em}
\end{figure}

\Cref{fig:qualitative} compares low and high gates in two training scenes.
In a scene of \texttt{Place Object Basket}, a high gate drops the box outside the basket, while a low gate succeeds.
In a scene of \texttt{Move Can Pot}, a low gate lets go of the can, while a high gate succeeds.
The learned gate is lower in the first scene and higher in the second, and succeeds in both.

On the hard tasks, \method is 7.1 points above the strongest published policy $\pi_{0.5}$ (63.8\% vs.\ 56.7\%).
Our video-free end is on par with Fast-WAM (48.7\% vs.\ 50.0\% on the hard tasks and 77.6\% vs.\ 77.8\% on all tasks).

\subsection{Comparison with Guidance and Fine-tuning}
\label{sec:guidance}

Classifier-free guidance (CFG)~\cite{ho2022classifier} uses both ends of one model without learning, with the imagined future as the condition.
At every denoising step, we run the model at $\gate{=}1$ and $\gate{=}0$ and combine the two action velocities as
\begin{equation}
  \hat{v}^{\Aset}=v^{\Aset}_{1}+w\,\big(v^{\Aset}_{1}-v^{\Aset}_{0}\big),
  \label{eq:cfg}
\end{equation}
so that $w{=}0$ and $w{=}{-}1$ recover the two ends.
We test fixed weights, and the adaptive weights of Temporal Ratio~\cite{mishra2026understanding}, $w=w_{\text{base}}\,\mathrm{clip}(\mathrm{TR}/\mathrm{TR}_0-1,\,0,\,2)$, where TR is the attention of the actions to the imagined future relative to the current frame and $\mathrm{TR}_0$ is its value at the first action chunk.

As \cref{tab:guidance} shows, \method outperforms every guidance setting, with one forward pass per denoising step instead of two.
Fixed guidance reaches at most 60.0\%, and the adaptive guidance of Temporal Ratio reaches 61.9\%, while \method reaches 63.8\%.
A gate learned from task success thus outperforms combining the two ends at inference time.

\method trains a gate policy for each task on top of the frozen model.
At the same training cost in GPU-hours, we instead update the model in two ways.
Fine-tuning trains the model on the demonstrations of each task for 2k steps.
Flow-based RL, as in $\pi_{\text{RL}}$~\cite{chen2025pirl}, learns from task success, but trains a LoRA of the action expert through Flow-SDE, with about ten times more parameters than the gate policy.
\Cref{tab:finetune} shows that fine-tuning lowers the success rate from 59.7\% to 58.6\%.
Flow RL raises it to 62.1\%, and \method to 63.8\%.
Learning how much to rely on the imagined future is a better use of the same training cost than learning the actions.

\subsection{When to Rely on the Imagined Future}
\label{sec:analysis}

We examine how the reliance on the imagined future varies along an episode, across initial states and across tasks.

\paragraph{Across progress.}
As \cref{fig:progress} shows, the chunk-wise gate learned by \method follows the phases of manipulation.
On \texttt{Blocks Ranking}, the gate peaks each time the robot places a block and dips each time it reaches for one, consistently across three training runs.
On \texttt{Place Can Basket}, the gate peaks when the can is placed and is lowest when the robot reaches for the basket handle.
The gate also follows the phases on three more tasks in the Suppl.
As \cref{tab:ablation_composition} shows, the learned gate varies with a standard deviation of 0.17 over the chunks of an episode.
The reliance on the imagined future thus changes within an episode.

\suppressfloats[t]
\begin{table}[t]
  \centering
  \caption{%
    \textbf{Comparison with classifier-free guidance.}
    CFG mixes the action velocities at $\gate{=}1$ and $\gate{=}0$ with a fixed weight $w$, and Temporal Ratio adapts $w$ from $w_{\text{base}}$, without training.
    Passes are per denoising step, and success is averaged over seven hard tasks.}
  \label{tab:guidance}
  \footnotesize
  \begin{tabular}{llcc}
    \toprule
    \multicolumn{2}{l}{Method} & Passes & Success (\%) \\
    \midrule
    \multirow{2}{*}{Fixed gate} & $\gate{=}0$ & 1 & 48.7 \\
                                & $\gate{=}1$ & 1 & 59.7 \\
    \midrule
    \multirow{3}{*}{\begin{tabular}[c]{@{}l@{}}CFG\\(Fixed guidance)\end{tabular}} & $w{=}{-}0.5$ & 2 & 57.3 \\
                                              & $w{=}0.3$    & 2 & 60.0 \\
                                              & $w{=}1.0$    & 2 & 58.6 \\
    \midrule
    \multirow{2}{*}{\begin{tabular}[c]{@{}l@{}}Temporal Ratio~\cite{mishra2026understanding}\\(Adaptive guidance)\end{tabular}} & $w_{\text{base}}{=}0.3$ & 2 & 61.9 \\
                                                                         & $w_{\text{base}}{=}1.0$ & 2 & 60.3 \\
    \midrule
    \rowcolor{bestcell} \method & learned $\gate_k$ & 1 & \textbf{63.8} \\
    \bottomrule
  \end{tabular}

  \vspace{0.8em}
  \caption{%
    \textbf{Comparison with fine-tuning and flow RL.}
    All methods start from the same endpoint-trained model, with the same training cost per task.
    Fine-tuning and Flow RL start from $\gate{=}1$ and update the model, while \method trains only the gate policy.}
  \label{tab:finetune}
  \begin{tabular}{lcccc}
    \toprule
    & $\gate{=}1$ & Fine-tuning & \begin{tabular}[c]{@{}c@{}}Flow RL~\cite{chen2025pirl}\\(LoRA)\end{tabular} & \cellcolor{bestcell}\method \\
    \midrule
    Success (\%) & 59.7 & 58.6 & 62.1 & \cellcolor{bestcell}\textbf{63.8} \\
    \bottomrule
  \end{tabular}
  \vspace{-0.8em}%
\end{table}

\begin{figure}[t]
  \centering
  \includegraphics[width=\linewidth]{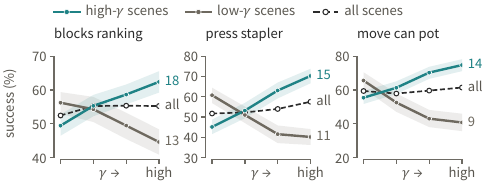}
  \caption{%
    \textbf{Success rate against the sampled $\gate$ for the scenes of each task.}
    Each task has up to 32 training scenes, and the numbers count those whose success rises with $\gate$.
    Scenes with no change are counted only in the average over all scenes.
    }
    \vspace{-0.5em}
  \label{fig:scenes}
\end{figure}

\paragraph{Across initial states.}
As \cref{fig:scenes} shows, scenes of the same task can favor opposite reliance.
On all three tasks, the high-$\gate$ and low-$\gate$ scenes keep opposite trends on held-out rollouts, while the trend over all scenes is weak.
The learned gate also differs across the scenes of a task, with a standard deviation of 0.07 in \cref{tab:ablation_composition}.
Which reliance works better thus depends on the initial state, and averaging over the scenes of a task hides this difference.

\paragraph{Across tasks.}
The reliance of a whole task aggregates multiple factors, including the atomic operations along the progress, such as reaching and placing, and the scenes set by its initial states.
Tasks differ in both, so their reliance differs too.
As the last row of \cref{tab:ablation_gain} shows, the mean gate of \method ranges from 0.29 on \texttt{Place Can Basket} to 0.74 on \texttt{Turn Switch}.
The two lowest, on \texttt{Place Can Basket} (0.29) and \texttt{Place Object Basket} (0.41), are the two tasks whose $\gate^\star$ in \cref{tab:main} is below 1.
Both factors also vary within a task, so a constant gate per task only averages over them.

\subsection{Ablation Studies}
\label{sec:ablation}
We ablate endpoint training and designs of the gate policy, with our default settings marked in gray. Each variant is evaluated with 64 rollouts per task.

\paragraph{Endpoint training.}
\Cref{tab:ablation_endpoint} studies our design of training only at the two ends of the gate.
Training at both ends works at every tested $\gate$, including the unseen $\gate{=}0.5$, with each end on par with its single-end model.
However, training at a single end (the video-free or joint-modeling policy) fails at the other end (9.3\% and 4.9\%).
Sampling $\gate$ uniformly from $[0,1]$ fails at $\gate{=}0$ (2.0\%).
Yet all four variants reach a similar training loss (0.114 to 0.117).
Training exactly at the two ends removes this train-test gap at both ends.\looseness=-1%

\suppressfloats[t]

\suppressfloats[t]
\begin{table}[t]
  \centering
  \caption{%
  \textbf{Ablation on sampling $\gate$ during training.}
  Success rate (\%) with $\gate$ fixed at test time, averaged over the seven hard tasks, and the training loss of \cref{eq:wam_loss} over the last 1k steps.
  \seenbox{Red} blocks highlight the $\gate$ each model is trained on.}
  \label{tab:ablation_endpoint}
  \vspace{-0.5em}
  \footnotesize
  \setlength{\tabcolsep}{4pt}
  \begin{tabular}{@{}lccccc@{}}
    \toprule
    & \multicolumn{4}{c}{Success rate (\%)} & \\
    \cmidrule(lr){2-5}
    Training gate & $\gate{=}0$ & $\gate{=}0.5$ & $\gate{=}1$ & Avg. & Loss \\
    \midrule
    $\gate{=}0$ only                                         & \cellcolor{seencell}\textbf{52.7} & 22.1 & 9.3 & 28.0 & 0.114 \\
    $\gate{=}1$ only                                         & 4.9  & \textbf{61.7} & \cellcolor{seencell}60.1 & 42.2 & 0.117 \\
    $\gate\sim\mathcal{U}[0,1]$                              & \cellcolor{seencell}2.0 & \cellcolor{seencell}60.8 & \cellcolor{seencell}\textbf{61.5} & 41.4 & 0.117 \\
    \rowcolor{bestcell} $\gate\sim\mathrm{Bern}\{0,1\}$ (ours) & \cellcolor{seencell}52.4 & 59.0 & \cellcolor{seencell}60.7 & \textbf{57.4} & 0.115 \\
    \bottomrule
  \end{tabular}
\end{table}

\begin{table}[t]
  \centering
  \caption{%
    \textbf{Ablation on state-conditioned gating.}
    Success rate (\%) on each hard task.
    With the global term $\xi$ alone in \cref{eq:gate_policy}, the gate is constant for each task.
    The last row gives the mean $\gate_k$ of \method.}
  \label{tab:ablation_gain}
  \vspace{-0.5em}
  \footnotesize
  \setlength{\tabcolsep}{1.7pt}
  \begin{tabular}{@{}lp{0pt}cccccccp{1pt}c@{}}%
    \toprule
    \multirow{2}{*}{Gate} && \multicolumn{7}{c}{Tasks} && \multirow{2}{*}{Avg.} \\
    \cmidrule(lr){3-9}
    && Micro. & Mug & Switch & Can & Blocks & Obj. & A2B && \\
    \midrule
    $\xi$ && 62.5 & 41.8 & \textbf{54.1} & 75.2 & 42.7 & 79.2 & 72.4 && 61.1 \\
    \rowcolor{bestcell} $\xi+u_k$ (Eq.~\ref{eq:gate_policy}) && \textbf{65.6} & \textbf{49.0} & 52.6 & \textbf{82.3} & \textbf{45.8} & \textbf{80.7} & \textbf{75.5} && \textbf{64.5} \\
    \midrule
    Mean $\gate_k$ && 0.709 & 0.573 & 0.736 & 0.294 & 0.495 & 0.408 & 0.605 && -- \\
    \bottomrule
  \end{tabular}
\end{table}

\begin{table}[t]
  \centering
  \caption{%
    \textbf{Ablation on the composition of the global and chunk-wise gates.}
    Entries average the seven hard tasks, with one gate-policy run per task.
    Slope is that of the sigmoid on $\xi$ (at most 0.25), and stability is 1 when $\xi$ moves in one direction throughout training.}
  \label{tab:ablation_composition}
  \vspace{-0.5em}
  \footnotesize
  \setlength{\tabcolsep}{3.5pt}
  \begin{tabular}{@{}lccccc@{}}
    \toprule
    & & \multicolumn{2}{c}{Std of $\gate_k$ over} & \multicolumn{2}{c}{Global gate $\xi$} \\
    \cmidrule(lr){3-4}\cmidrule(l){5-6}
    & Success (\%) & chunks\,{\scriptsize$\uparrow$} & scenes\,{\scriptsize$\uparrow$} & slope\,{\scriptsize$\uparrow$} & stability\,{\scriptsize$\uparrow$} \\
    \midrule
    Additive              & 62.1      & 0.01      & 0.01      & 0.22      & \textbf{0.82} \\
    \rowcolor{bestcell} Multiplicative & \textbf{64.5} & \textbf{0.17}      & \textbf{0.07}      & \textbf{0.23}      & 0.78 \\
    \bottomrule
  \end{tabular}
\end{table}

\paragraph{State-conditioned gating.}
Without the chunk-wise term $u_k$, our gate policy reduces to one constant gate per task, still learned from task success.
As \cref{tab:ablation_gain} shows, this constant gate is 3.4 points lower on average (61.1\% vs.\ 64.5\%) and is better only on \texttt{Turn Switch}.
Setting the gate from the state brings a gain beyond a constant gate per task.

\paragraph{Gate composition.}
We compare our multiplicative composition in \cref{eq:gate_policy} with the additive form $\gate_k=\mathrm{sigmoid}(\xi+u_k)$ in \cref{tab:ablation_composition}.
The std of $\gate_k$ shows how much the gate adapts, and the slope and stability show whether $\xi$ keeps learning.
In the additive form, the two terms share one sigmoid, so a chunk-wise term large enough to adapt the gate saturates it and stops $\xi$ from learning (slope 0.02 on \texttt{Blocks Ranking}), while a small one leaves the gate almost fixed (std 0.01).
The additive form reaches 62.1\%, close to the constant gate in \cref{tab:ablation_gain} (61.1\%).
The multiplicative form keeps the chunk-wise term out of the sigmoid of $\xi$, so its gate adapts (std 0.17 over chunks and 0.07 over scenes) while $\xi$ learns as well, raising the success rate by 2.4 points.

\subsection{Real-world Evaluations}
\label{sec:real-world}

\begin{figure}[t]
  \centering
  \includegraphics[width=\linewidth]{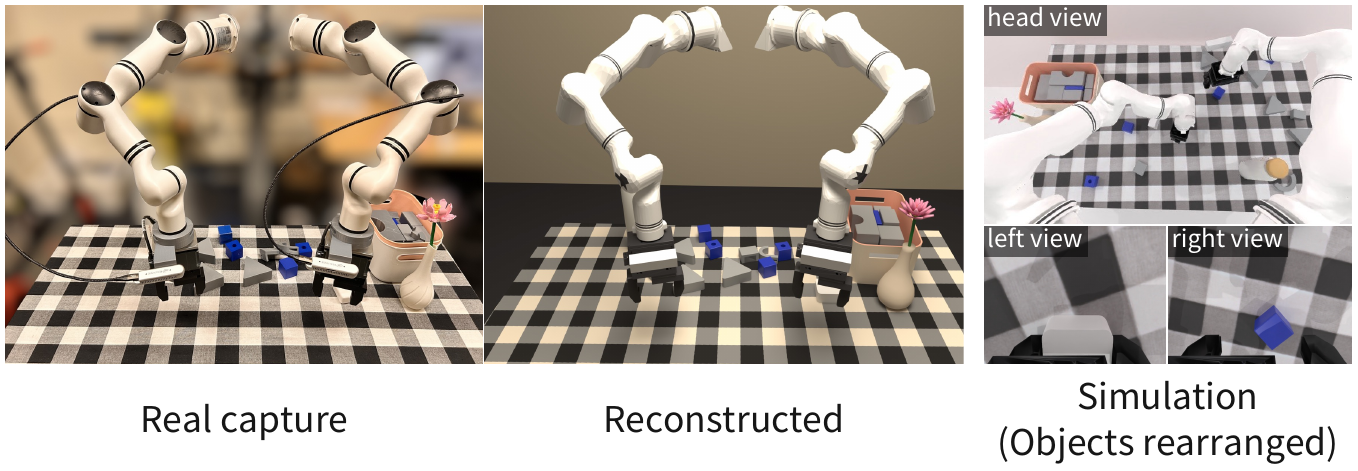}%
  \vspace{-0.5em}
  \caption{%
    \textbf{Real-to-Sim-to-Real.}
    Given captured real images, we deploy a coding agent (Opus~5.5) to reconstruct the workspace for efficient data collection and online rollouts.}
  \label{fig:real2sim}
\end{figure}

To evaluate \method in the real world, we task a dual-arm RealMan robot with \texttt{Adapter Packing}.
As \cref{fig:real2sim} shows, we adopt a real-to-sim-to-real pipeline to save the human effort of data collection and online rollouts.
Specifically, we deploy coding agents (\textit{e.g.}, Claude Opus~5.5) to reconstruct the real workspace in simulation from RGB images.
We then train all policies in simulation (50 episodes per task) and deploy them on the real robot for 20 trials each.

As \cref{tab:real2sim} shows, \method outperforms Fast-WAM and both fixed policies, with the sim-to-real gap lowering all real-robot success rates.
On the RealMan platform, it improves the success rate from 30\% and 25\% for the joint-modeling and video-free ends to 45\%.
Since the two ends and \method share one model, this gain comes from the gate policy.

\begin{table}[t]
  \centering
  \caption{%
    \textbf{Real-world evaluation results.}
    Success rates in simulation and the real world (20 trials). Task descriptions, evaluation protocols and more details are provided in the Suppl.}
  \label{tab:real2sim}
  \footnotesize
  \setlength{\tabcolsep}{3.5pt}
  \begin{tabular}{lcccc}
    \toprule
    & Fast-WAM & $\gate{=}0$ & $\gate{=}1$ & \cellcolor{bestcell}\method \\
    \midrule
    Simulation & 41/100 & 40/100 & 45/100 & \cellcolor{bestcell}\textbf{52/100} \\
    Real-world       & 5/20 (25\%) & 5/20 (25\%) & 6/20 (30\%) & \cellcolor{bestcell}\textbf{9/20 (45\%)} \\
    \bottomrule
    \vspace{-2.5em}
  \end{tabular}
\end{table}
\section{Conclusion}
\label{sec:conclusion}

We have presented \textbf{\method}, which gates the attention from action tokens to the imagined future, with the video-free and joint-modeling policies at its two ends, and learns from task success to set the gate for each action chunk.
On RoboTwin 2.0 and the RealMan platform, it outperforms fixed endpoint policies and the best-of-three fixed-gate oracle of each task.

\paragraph{Limitations and future work.}
Learning the gate policy takes online rollouts, which are costly on a real robot. Though our real-to-sim-to-real pipeline helps, the performance gap remains.
Additionally, \method maintains nearly the same computation cost as the joint-modeling policy at inference.
A direct future improvement is to combine gate learning with existing video partial denoising methods~\cite{hu2025video,pai2026mimic,liao2026genie}, which is beyond our scope.

\section*{LLM Usage Statement}
We used Claude Code and ChatGPT to help structure the outline, revise and polish the grammar, and organize the related work.
Claude also reviewed our training and evaluation code for bugs and helped set up the real-to-sim environment.

{
    \small
    \bibliographystyle{ieeenat_fullname}
    \bibliography{main}
}

\end{document}